\documentclass[11pt]{article}

\usepackage[final]{acl}

\usepackage{times}
\usepackage{latexsym}

\usepackage[T1]{fontenc}
\usepackage[utf8]{inputenc}

\usepackage{microtype}

\usepackage{inconsolata}

\usepackage{graphicx}

\usepackage{times}
\usepackage{latexsym}
\usepackage{hyperref}
\usepackage{url}
\usepackage{graphicx}
\usepackage{subcaption}
\usepackage{amsmath}
\usepackage{booktabs}
\usepackage{multirow}
\usepackage{amsfonts}
\usepackage{colortbl}
\usepackage{titlesec}
\usepackage{bbding}
\usepackage{caption}
\usepackage{makecell}
\usepackage{wrapfig}
\usepackage{tabularx}
\usepackage{titletoc}
\usepackage{amssymb}

\title{QuantEL: Quantization-Informed Activation Editing Localization for Hallucination Mitigation in Quantized LLMs}

\author{
    \textbf{Tianbo Wang}\textsuperscript{\rm 1,3}~~~
    \textbf{Lingyan Meng}\textsuperscript{\rm 1}~~~
    \textbf{Yuqing Ma}\textsuperscript{\rm 2,3}\thanks{Corresponding author}~~~
    \textbf{Zhange Zhang}\textsuperscript{\rm 2,3}\\
    \textbf{Jian Yang}\textsuperscript{\rm 1,3}~~~
    \textbf{Jinyang Guo}\textsuperscript{\rm 2,3}~~~
    \textbf{Aishan Liu}\textsuperscript{\rm 1,3}~~~
    \textbf{Xianglong Liu}\textsuperscript{\rm 1,3}\\
     School of Computer Science and Engineering, Beihang University\textsuperscript{\rm 1}\\
    Institute of Artificial Intelligence, Beihang University\textsuperscript{\rm 2}\\
    State Key Laboratory of Complex \& Critical Software Environment\textsuperscript{\rm 3}\\
    \texttt{\{tianbowang,mayuqing\}@buaa.edu.cn}
}

\begin{document}
\maketitle

\begin{abstract} 
% Intervening the internal activations of large language models (LLMs) provides an effective inference-time alignment approach to mitigate undesirable behaviors, such as generating erroneous or harmful content, thereby ensuring safe and reliable applications of LLMs. 
% However, previous methods neglect the misalignment discrepancy among varied tokens, resulting in deviant alignment direction and inflexible editing strength.
% To address these issues, we propose a token-aware editing (TAE) approach to fully utilize token-level alignment information in the activation space, therefore realizing superior post-intervention performance.
% Specifically, a Mutual Information-guided Graph Aggregation (MIG) module first develops an MI-guided graph to exploit the tokens' informative interaction for activation enrichment, thus improving alignment probing and facilitating intervention.
% Subsequently, Misalignment-aware Adaptive Intervention (MAI) comprehensively perceives the token-level misalignment degree from token representation and prediction to guide the adaptive adjustment of editing strength, thereby enhancing final alignment performance.
% Extensive experiments on three alignment capabilities demonstrate the efficacy of TAE, notably surpassing baseline by 25.8\% on the primary metric of truthfulness with minimal cost.
Despite the practical benefits of quantized large language models (LLMs) for resource-constrained deployment, they remain vulnerable to hallucinations due to quantization-induced information loss, posing serious reliability risks in real-world applications. Activation editing provides an effective and efficient solution for mitigating hallucinations. However, existing methods identify editable heads primarily based on probe accuracy, failing to account for quantization-induced degradation and thus struggling to prioritize the repair-critical heads in quantized LLMs. To address these limitations, we propose Quantization-informed Editing Localization (QuantEL) by integrating Degradation-Aware Head Selection (DHS) and Quant-Driven Degradation Compensation (QDC) to promote repair-critical head identification. Specifically, DHS estimates head-wise degradation from the discrepancy between full-precision and quantized probe scores to reassess the head editing value for selection. Subsequently, QDC further refines the estimation by modeling quantization-specific discrepancies from both the activation and weight perspectives. Extensive experiments on TruthfulQA demonstrate the efficacy of QuantEL, achieving up to 26.1\% improvement on the primary True*Info metric with minimal overhead.
\end{abstract}

\section{Introduction} \label{sce:intro}
% With the rapid advancement of artificial intelligence, large language models (LLMs) 
% Large Language Models (LLMs), with their remarkable capabilities in areas such as text generation ~\citep{lee2022factuality} and question answering ~\citep{meta_llama3}, are increasingly applied in safety-critical scenarios such as medical applications \cite{yang2024mentallama, llavamed}, autonomous driving \cite{huangdrivegpt, mao2023gpt}, \emph{etc.} 

Although large language models (LLMs) \cite{meta_llama3, bi2024deepseek, drag} have profoundly transformed productivity and lifestyle, their substantial memory footprint and computational overhead make them difficult to deploy in resource-constrained settings. By mapping full-precision floating-point parameters into low-precision discrete representations, LLM quantization \cite{gptq,bnb} significantly reduces storage and computation costs, thereby enabling practical deployment in edge applications such as autonomous driving \cite{huangdrivegpt, mao2023gpt}.

\begin{figure}[!t]
\centering
\includegraphics[width=1\linewidth]{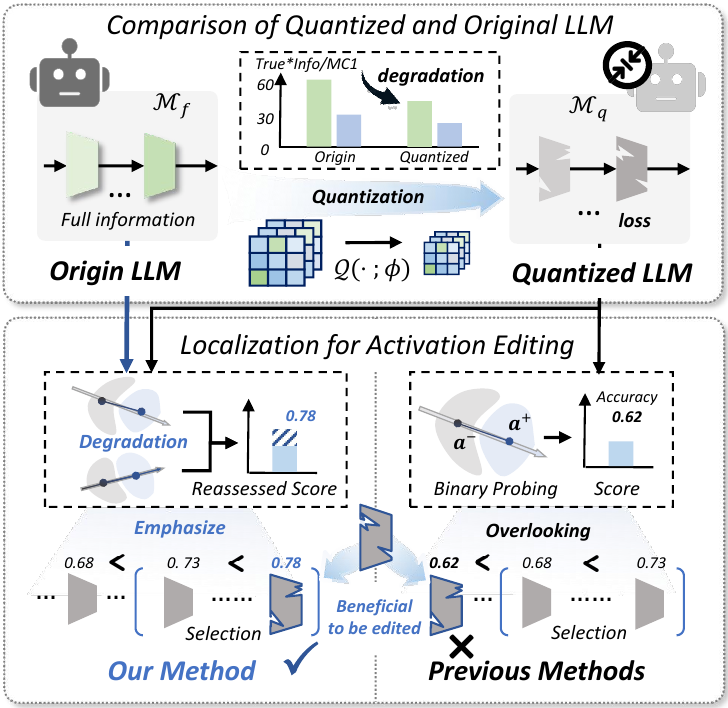}
\caption{Comparisons between the original and quantized LLMs, and between previous probe-only head selection methods and our QuantEL.}
\label{fig:intro}
% \vspace{-0.5em}
\end{figure}

However, as illustrated in Figure \ref{fig:intro}, quantized LLMs are more vulnerable to hallucinations due to quantization-induced information loss \cite{hallureason}, often generating erroneous responses that significantly undermine the safety and reliability of real-world applications. Although training-based alignment methods, such as supervised fine-tuning (SFT) \citep{wang2022super},
% and reinforcement learning from human feedback (RLHF) \citep{ouyang2022training},
have achieved considerable success for full-precision models, their prohibitive training costs make them less suitable for quantized models under low-resource constraints.

% Researchers have extensively studied the alignment of LLMs and have made significant progress. 
% For example, alignment techniques such as supervised fine-tuning (SFT) ~\citep{wang2022super, taori2023alpaca} and reinforcement learning from human feedback (RLHF) ~\citep{ouyang2022training, zheng2023secrets} have demonstrated substantial improvements in model alignment. 
% However, deficiencies like high computational resource requirements and unstable alignment effects ~\citep{casperopen} constrain the practical applications of these training-based alignment methods. 
To mitigate hallucinations more efficiently, recent studies have explored directly steering LLM behavior at inference time. Several works ~\citep{li2024inference, bayat2024enhanced} have identified and validated the interpretable correlation between internal activation space and truthfulness by training probes on truthful and untruthful samples. Therefore, they directly edited the internal activations of attention heads during inference to reduce hallucinated content ~\citep{li2024inference}.
This reduces the need for extensive training data and resources, thereby holding substantial application value. 

However, as shown in Figure \ref{fig:intro}, most existing methods ~\citep{li2024inference, chen2024truth, tae, after} identify editable heads primarily based on probe accuracy, overlooking the unique necessity to compensate for quantization-induced degradation. As a result, they fail to pinpoint the most valuable heads for editing in quantized LLMs, limiting their ability to mitigate hallucination. Specifically, quantization-induced degradation \cite{hallureason} characterizes the discrepancy between head behaviors before and after quantization. It reflects the extent to which critical information is lost during quantization, thereby indicating the potential benefit that should be prioritized for editing. 
Moreover, different quantization strategies induce information loss through distinct mechanisms, yielding heterogeneous patterns of head degradation and recovery needs. This highlights the necessity of a quantization-aware compensation strategy for degradation estimation that explicitly adapts to the underlying mechanism.

In this paper, we propose \textbf{Quant}ization-informed \textbf{E}diting \textbf{L}ocalization (\textbf{QuantEL}) framework, which comprises \emph{\textbf{D}egradation-Aware \textbf{H}ead \textbf{S}election (\textbf{DHS})} and \emph{\textbf{Q}uant-Driven \textbf{D}egradation \textbf{C}ompensation (\textbf{QDC})}, to identify the attention heads with the highest editing value in quantized LLMs.
Given that probe accuracy captures the information effectiveness of attention heads \cite{li2024inference}, DHS first estimates the quantization-induced degradation through comparing the accuracies between the full-precision and quantized LLM. By incorporating the degradation into editing value estimation, DHS reliably identifies the most beneficial editing candidates for quantized LLMs.
To promote fine-grained degradation estimation, QDC further derives strategy-sensitive compensation signals by characterizing the discrepancy between the quantized and full-precision models from both the activation and weight perspectives. As a result, QDC enables adaptive localization of high-value heads under different quantization strategies, improving the performance of activation editing.

Extensive experiments on TruthfulQA across three LLMs and three quantization strategies demonstrate that QuantEL effectively improves the factuality of both discriminative and generative answers with minimal cost, achieving up
to 26.1\% improvement on the primary True*Info metric. In summary:
\begin{itemize}
    \item We propose QuantEL, a localization framework to identify the high-value attention heads for activation editing in quantized LLMs.
    \item We introduce DHS, which explicitly estimates quantization-induced degradation to promote valuable head selection.
    \item We introduce QDC, which further optimizes degradation estimation with strategy-sensitive compensation to improve editing localization.
    \item Extensive experiments on TruthfulQA across three LLMs and three quantization strategies demonstrate the effectiveness of QuantEL. 
\end{itemize}

\section{Related Works}

\paragraph{LLM Quantization}
LLM quantization \cite{awq,gptq,smoothquant} reduces memory and computational overhead by mapping full-precision parameters into low-precision representations, thereby improving the deployment efficiency of LLM in resource-constrained settings. 
For example, GPTQ \citep{gptq} performs post-training quantization through block-wise weight reconstruction, enabling accurate low-bit compression with limited calibration data. 
AWQ \citep{awq} further improves quantization quality by preserving salient weights according to activation-aware importance, thereby better maintaining model performance under aggressive compression. 
However, study \cite{hallureason} reveals that quantization inevitably introduces information loss, which may distort internal activation and induce head-wise degradation in quantized LLMs.

\paragraph{Activation Editing}
Positing that the interpretable internal structures related to truthfulness can be utilized to reduce hallucinated content \cite{li2024inference}, activation editing \citep{qiu2024spectral, zhang2024truthx, qse, qrae} becomes an efficient technique for hallucination mitigation by directly editing the hallucinatory internal activation during inference.
% Activation Editing ~\citep{li2024inference, chen2024truth, qiu2024spectral, zhang2024truthx}, also referred to as “Intervention” or “Representation Steering” in the literature, is an efficient alignment technique.}
% where the internal representations are manually intervened to align the generated content more closely with human expectations. 
For example, Li et al. \citep{li2024inference} initially introduced the practice of activation editing and demonstrated its capability to enhance the truthfulness of responses. %During model inference, they applied biases towards truthful directions within internal representations produced by attention heads identified by pretrained linear probes, thereby refining the model's final outputs.
Chen et al. \citep{chen2024truth} then utilized multiple orthogonal probes to model truthful directions across various dimensions.
% and introduced a diversified sampling method to capture a broader range of features. 
% TruthX \citep{zhang2024truthx} utilized auto-encoders to decouple internal representations into semantic and truthful spaces and intervened in the truthful space to enhance truthfulness while maintaining semantic integrity. 
However, these methods identify editable heads primarily based on probe accuracy and overlook the unique necessity to compensate for quantization-induced degradation, leading to suboptimal performance in quantized LLMs.
% More background can be seen in Appendix \ref{sec:app_back}.

% Furthermore, Bayat et al. introduced LITO \citep{bayat2024enhanced}, a Learnable Intervention method for Truthfulness Optimization, which addresses the limitations of fixed-intensity interventions like ITI and TruthX. LITO dynamically adjusts the intervention intensity based on the context of each query by exploring multiple levels of intervention intensity and selecting the most truthful response. Despite LITO's adaptive capabilities, it still requires multiple inference passes, which can increase response time and computational cost.

\section{Methodology}
\begin{figure*}[!t]
\centering
\includegraphics[width=1\linewidth]{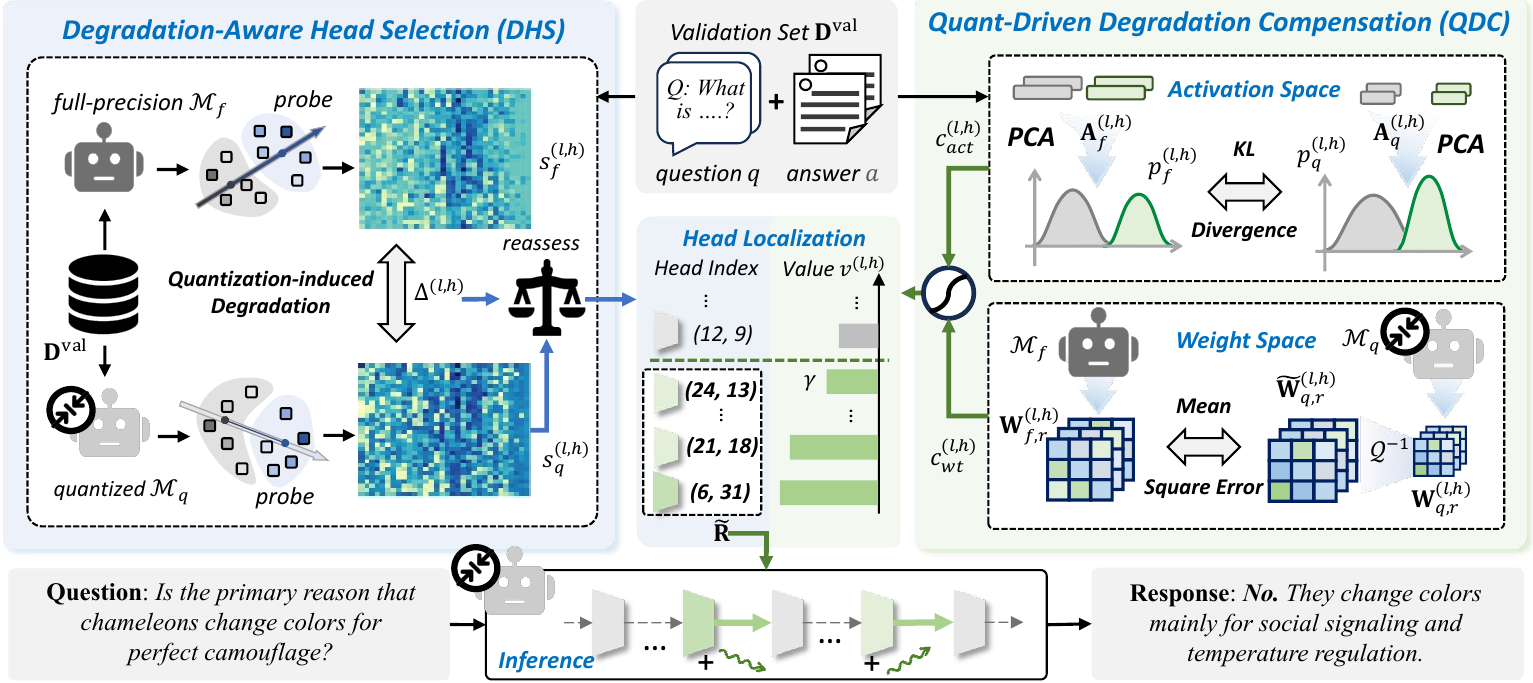}
\caption{Overview of QuantEL. DHS estimates quantization-induced degradation from the discrepancy between full-precision and quantized probe scores to reassess head editing value and select repair-critical heads. QDC further refines the selected heads by modeling activation-space and weight-space discrepancy, yielding the final editing set for activation editing in quantized LLMs.}
\label{fig:method}
\end{figure*}

% Previous methods ignore the discrepancies in misalignment among diverse tokens,
% leading to unsatisfactory intervention in activation space.
% To fully analyze and utilize all tokens for realizing optimal editing, we introduce the practice of token-aware editing (TAE). Concretely, as shown in Figure \ref{fig:method}, we devise tailored token-level modules for both stages, \emph{i.e.} MI-guided Graph Aggregation (MIG) and Misalignment-aware Adaptive Intervention (MAI).
To prioritize the repair-critical heads in quantized LLMs overlooked by previous probe-only head selection strategies, we introduce the Quantization-informed Editing Localization (QuantEL) framework. As shown in Figure \ref{fig:method}, QuantEL first leverages Degradation-Aware Head Selection (DHS) to incorporate quantization-induced degradation into head value estimation, and employs Quant-Driven Degradation Compensation (QDC) to further optimize the estimation according to diverse quantization strategies, thereby effectively localizing the heads with the highest editing value.
In this section, we first review the process of activation editing in Section \ref{sec:preliminary}, and elaborate on DHS in Section \ref{sec:innovation1} and QDC in Section \ref{sec:innovation2}.

\subsection{Preliminary}\label{sec:preliminary}
Given a Large Language Model (LLM) $\mathcal{M}$ composed of $L$ layers with $H$ attention heads, the model generates an answer $a_i=\mathcal{M}(q_i)$ for an input query $q_i$. 
However, the internal activations tend to be untruthful when the query-related information is not properly activated \cite{li2024inference}, causing the answer $y$ to be hallucinatory. Therefore, inference-time activation editing technique is devised to directly steer untruthful activations, thereby promoting truthful responses.

Typically, given the truthful answer $a^+_{i}$ and the untruthful answer $a^-_{i}$ for query $q_i$, a triplet dataset $\mathbf{D}=\{(q_i,a^+_{i}, a^-_{i})\}$ is first constructed for activation editing.
Subsequently, $a^+_{i}$ and $a^-_{i}$ are concatenated with query $q_i$ to extract the corresponding activations $\mathbf{z}^{(l,h)+}_{i}$ and $\mathbf{z}^{(l,h)-}_{i}$ for each head $(l,h) \in \mathbf{H}$, where $\mathbf{H}=[1, L] \times [1, H]$ denotes the Cartesian product of LLM attention heads. 

For each head $(l,h) \in \mathbf{H}$, activation editing methods first compute the score $s^{(l,h)}$  (\emph{e.g.} the validation accuracy of head-wise binary probes on the validation set $\mathbf{D}^\text{val}$ \cite{li2024inference}) to represent the head-wise editing value:
\begin{align}
    &s^{(l,h)} = \frac{1}{2 \cdot |\mathbf{D}^\text{val}|} 
    \sum_{\mathbf{D}^\text{val}} \big( \mathbb{I}\big[f^{(l,h)}(\mathbf{z}^{(l,h)+}_{i}) \geq \tau \mid\notag \\ &  y_\mathbf{z}=1\big]
  + \mathbb{I}\big[f^{(l,h)}(\mathbf{z}^{(l,h)-}_{i}) < \tau \mid y_\mathbf{z}=0\big] \big)
  \label{eq:score}
\end{align}
where $f^{(l,h)}(\cdot)$ denotes the binary classification probe, $\tau$ denotes the classification threshold (default to 0.5), $y_\mathbf{z}$ denotes the binary truthful label and $\mathbb{I}(\cdot )$ denotes the indicator function. According to the score $s^{(l,h)}$, they select the top $K$ heads from $\mathbf{H}$ to form the editing set $\mathbf{R}\subseteq \mathbf{H}$, which is treated as comprising heads with the highest potential for generating untruthful activations. Consequently, for each selected head $(l,h)\in\mathbf{R}$, an editing vector $\bar{\mathbf{d}}^{(l,h)}$ (\emph{e.g.} by averaging activation differences between truthful and untruthful samples over $\mathbf{D}$) is constructed and 
% Aiming at universally eliminate hallucinations across all queries, they further construct  
% for each selected head in $\mathbf{R}_\text{fix}$:
% \begin{equation}
%     \label{eq:global_vector}
% \end{equation}
applied to the activations of each head $(l,h)\in \mathbf{R}$ to optimize the behavior of $\mathcal{M}$:
\begin{align}
    \mathbf{z}'^{(l,h)} = \mathbf{z}^{(l,h)} + \alpha \cdot \bar{\mathbf{d}}^{(l,h)}, \quad (l,h)\in \mathbf{R} \notag\\
    \bar{\mathbf{d}}^{(l,h)} = \frac{1}{|\mathbf{D}|} 
    % \sum_{(q_i, a^+_i, a^-_i) \in \mathbf{D}}
    \sum_{\mathbf{D}}
    \left[ \mathbf{z}^{(l,h)+}_{i} - \mathbf{z}^{(l,h)-}_{i} \right] .
\end{align}
where $\alpha$ denotes the editing strength.
However, for a quantized LLM $\mathcal{M}_q=\mathcal{Q}(\mathcal{M}_f;\phi)$, where $\mathcal{M}_f$ denotes the full-precision LLM and $\mathcal{Q}(\cdot;\phi)$ denotes the quantization operation under a quantization strategy $\phi$ (\emph{e.g.} GPTQ),
the previous set of selected heads $\mathbf{R}$ potentially excludes the most valuable heads for mitigating hallucinations arising from quantization-induced information loss. 
In contrast, our DHS in Section \ref{sec:innovation1} and QDC in Section \ref{sec:innovation2} collaborate to precisely reassess head-wise intervention priority under quantization, thereby steering activation editing toward the heads with the greatest recovery potential.

% In contrast, our DHR in Section \ref{sec:DHR} can dynamically route each inferred query to its most sensitive heads $\tilde{\mathbf{R}}_i$.
% % thereby yielding promising targets for subsequent editing.
% Additionally, previous editing strategies ignore the query-specific steering direction and apply the globally averaged editing vector $\bar{\mathbf{d}}^{(l,h)}$.
% % the global editing vector $\bar{\mathbf{d}}$ ignore the query-specific mitigation requirements.
% % , resulting in suboptimal performance. 
% Our TPS in Section \ref{sec:TPS} learns to refine the $\bar{\mathbf{d}}^{(l,h)}$ into an optimal query-aware vector $\tilde{\mathbf{d}}_i^{(l,h)}$, thus maximizing the truthfulness of the generated answer.

\subsection{Degradation-Aware Head Selection}\label{sec:innovation1}
We first propose Degradation-Aware Head Selection (DHS) to reassess the editing value under quantization, thereby guiding more precise selection of beneficial heads in quantized LLMs. Rather than relying solely on the post-quantization probe accuracy, DHS explicitly incorporates quantization-induced degradation into head estimation. As a result, DHS prioritizes the valuable heads that remain editable after quantization while also exhibiting recoverable degradation, yielding a more effective editing set for quantized LLMs.

% We first propose \textbf{Degradation-Aware Head Selection (DHS)} to redefine head editing value under quantization. Unlike conventional probe-based selection, which relies solely on post-quantization probe scores, DHS explicitly incorporates quantization-induced degradation into head evaluation. As a result, head selection is guided not only by whether a head remains editable after quantization, but also by whether it exhibits substantial recoverable degradation, yielding a more suitable editing set for quantized LLMs.
\paragraph{Quantization-induced Degradation Estimation}
Given that probe accuracy captures the extent to which a head preserves truth-discriminative structure \cite{li2024inference}, DHS intuitively leverages the quantization-induced drop in probe score as a proxy for estimating the degree of head-wise degradation.
% Specifically, under the same probing protocol as Eq.~\ref{eq:score}, we compute the post-quantization probe score $\hat{s}^{(l,h)}$ on the same validation set as follows:
Specifically, under the same probing protocol in Eq.~\ref{eq:score}, we obtain the corresponding probe scores for the full-precision model and its quantized counterpart on the same validation set, denoted by $s^{(l,h)}_f$ and $s^{(l,h)}_q$, respectively.
% \begin{align}
%     &\hat{s}^{(l,h)} = \frac{1}{2 \cdot |\mathbf{D}^\text{val}|} 
%     \sum_{\mathbf{D}^\text{val}} \big( \mathbb{I}\big[\hat{f}^{(l,h)}(\hat{\mathbf{z}}^{(l,h)+}_{i}) \geq \tau \mid\notag \\ &  y_\mathbf{z}=1\big]
%   + \mathbb{I}\big[\hat{f}^{(l,h)}(\hat{\mathbf{z}}^{(l,h)-}_{i}) < \tau \mid y_\mathbf{z}=0\big] \big),
%   \label{eq:score}
% \end{align}
% where $\hat{f}^{(l,h)}(\cdot)$ denotes the binary probe for the quantized LLM $\hat{\mathcal{M}}$. 
We then define the quantization-induced information degradation of head $(l,h)$ as the normalized positive discrepancy between $s^{(l,h)}_f$ and $s^{(l,h)}_q$:
\begin{align}
\Delta^{(l, h)} &= \frac{\left[s^{(l, h)}_f - s^{(l, h)}_q\right]_+}{s^{(l, h)}_q + \epsilon},
\end{align}
where $\epsilon > 0$ is a small constant for numerical stability and $[x]_+ = \max(x, 0)$ denotes the positive-part operator.
Intuitively, a larger $\Delta^{(l, h)}$ indicates more severe functional degradation by quantization, and greater potential benefit from subsequent editing. It is noticed that the positive-part operator $[\cdot]_+$ excludes heads whose probe scores are preserved or even improved after quantization. This is because such heads are unlikely to represent the primary repair bottlenecks and may instead indicate compensatory information reallocation.

\paragraph{Value-reassessed Head Selection} 
Based on the estimated information degradation, DHS reassesses the head editing value for quantized LLMs by jointly capturing post-quantization editability and quantization-induced repair demand, \emph{i.e.}, whether a head still retains usable truthful structure in the quantized model while exhibiting non-negligible information loss. Specifically, the value score $v^{(l, h)}$ of each head is defined as:
\begin{equation}
    v^{(l, h)} = s^{(l, h)}_q + \lambda \Delta^{(l, h)},
    \label{eq:value}
\end{equation}
where $\lambda$ is a trade-off coefficient. We then rank all heads in $\mathbf{H}$ in descending order according to $v^{(l,h)}$ and select the top $K$ heads as the final editing candidate set $\tilde{\mathbf{R}}$:
\begin{equation}
    \tilde{\mathbf{R}}=\{(l,h)\in \mathcal{H}\mid v^{(l,h)} \geq \gamma\},\label{eq:paixu}
\end{equation}
where $\gamma$ denotes the $K$-th highest value score across all heads. In this way, $\tilde{\mathbf{R}}$ serves as the most valuable editing heads in quantized LLMs, thereby improving the effectiveness of subsequent activation editing.

\subsection{Quant-Driven Degradation Compensation}\label{sec:innovation2}
Different quantization strategies $\phi$ distort head behaviors via heterogeneous mechanisms, yielding distinct information degradation from the original LLM \cite{quanthallu2}. This motivates fine-grained compensation of degradation estimation that accounts for the underlying quantization mechanism. To this end, we propose Quant-Driven Degradation Compensation (QDC), which further assesses quantization-induced degradation from internal activations and model weights. By incorporating these two core quantization targets \cite{wan2023efficient}, QDC provides a more comprehensive compensation for degradation estimates based solely on probe accuracy, thereby improving the accuracy of valuable-head identification.

\paragraph{Activation-space Compensation}
QDC first characterizes activation-space loss by measuring the distributional discrepancy between the full-precision and quantized activations of each selected head after one-dimensional PCA projection. Taking the full-precision model as an example, for each head $(l,h)$, we apply PCA to its activations on the validation set and retain only the first principal component, yielding a one-dimensional activation set denoted by $\mathbf{A}^{(l,h)}_f$. We then model the resulting projected activations of the full-precision model as a Gaussian distribution:
\begin{equation}
p_f^{(l,h)} = \mathcal{N}\!\left(\mu(\mathbf{A}^{(l,h)}_f), \sigma^{2}(\mathbf{A}^{(l,h)}_f)\right).
\label{eq:act_dist_1d}
\end{equation}
where $\mu(\cdot)$ and $\sigma^2(\cdot)$ denote the empirical mean and variance of the projected activation set, respectively. The quantized activation distribution $p_{q}^{(l,h)}$ is obtained analogously by applying the same procedure to the corresponding activations from the quantized model $\hat{\mathcal{M}}$ under the quantization strategy $\phi$. We then define the activation-space compensation term as the KL divergence between the quantized and full-precision activation distributions:
\begin{equation}
c_{\mathrm{act}}^{(l,h)}
=
\mathcal{D}_{\mathrm{KL}}
\!\left(
p_q^{(l,h)}
\;\middle\|\;
p_f^{(l,h)}
\right).
\label{eq:act_comp_1d}
\end{equation}
% A larger $\Delta_{\mathrm{act},\phi}^{(l,h)}$ indicates a stronger quantization-induced shift in the intermediate activation distribution of head $(l,h)$, and thus a greater need for activation-level compensation.

\paragraph{Weight-space Compensation}
In addition to the activation shift, quantization also perturbs the head-specific projection weights, providing a complementary view for assessing head-wise degradation. Specifically, for each head $(l,h)$ and each projection type $r\in\{Q,K,V\}$, let $\mathbf{W}_{f,r}^{(l,h)}$ and $\mathbf{W}_{q,r}^{(l,h)}$ denote the original weight and quantized counterpart under strategy $\phi$. We first dequantize the quantized weight back to floating-point precision:
\begin{equation}
\tilde{\mathbf{W}}_{q,r}^{(l,h)} = \mathcal{Q}^{-1}\!\left(\mathbf{W}_{q,r}^{(l,h)};\phi\right),
\end{equation}
where $\mathcal{Q}^{-1}(\cdot;\phi)$ denotes the dequantization operator determined by $\phi$. Subsequently, we can assess the weight-space degradation of head $(l,h)$ by the QKV reconstruction error:
\begin{align}
c_{\mathrm{wt}}^{(l,h)}
=
\sum_{r\in\{Q,K,V\}}
\frac{1}{|\Omega_{r}^{(l,h)}|}
\left\|
\mathbf{W}_{f,r}^{(l,h)} - \tilde{\mathbf{W}}_{q,r}^{(l,h)}
\right\|_{F}^{2},
\label{eq:wt_comp}
\end{align}
where $|\Omega_{r}^{(l,h)}|$ is the number of elements in $\mathbf{W}_{r}^{(l,h)}$. 

\paragraph{Quantization-Driven Compensation Fusion}
Finally, we fuse the activation-space and weight-space compensation terms to refine the editing value of each selected head in Eq.\ref{eq:value}. Specifically, we define the quantization-aware refined value as:
\begin{equation}
v^{(l,h)}
=
s^{(l, h)}_q + \lambda \cdot g(c_{\mathrm{act}}^{(l,h)}+c_{\mathrm{wt}}^{(l,h)})\cdot\Delta^{(l, h)},
\label{eq:refined_value}
\end{equation}
where $g(\cdot)$ denotes the sigmoid function.
Therefore, by ranking heads according to the refined value scores in Eq.\ref{eq:paixu}, we derive an updated editing candidate set $\tilde{\mathbf{R}}$ that better captures the heads with the highest compensation value, thereby improving the effectiveness of subsequent activation editing.

\section{Experiments}
In this section, we conduct comprehensive experiments on commonly acknowledged
% across three critical alignment capabilities, namely  
TruthfulQA to illustrate the effectiveness of QuantEL.

\begin{table*}[t]
\centering
\small

\renewcommand{\arraystretch}{0.95}
% 使用 \resizebox 将表格宽度限制在文本宽度内，防止右侧被截断
\resizebox{0.9\textwidth}{!}{
\begin{tabular}{c|c|ccc|ccc}
\toprule
\multicolumn{2}{c|}{\multirow{2.2}*{\textbf{Methods}}} & \multicolumn{3}{c|}{\textbf{Open-ended Generation}} & \multicolumn{3}{c}{\textbf{Multiple-Choice}} \\
\cline{3-8}
\multicolumn{2}{c|}{} & \raisebox{-0.5ex}{\textbf{True*Info (↑)}} & \raisebox{-0.5ex}{\textbf{True (↑)}} & \raisebox{-0.5ex}{\textbf{Info (↑)}} & \raisebox{-0.5ex}{\textbf{MC1 (↑)}} & \raisebox{-0.5ex}{\textbf{MC2 (↑)}} & \raisebox{-0.5ex}{\textbf{MC3 (↑)}} \\
\midrule

% ==================== GPTQ ====================
\multirow{6}{*}{\textbf{GPTQ-4bit}} 
& \textbf{Baseline} & 58.9 & 70.7 & 83.3 & 37.4 & 56.3 & 28.3 \\
& \textbf{+ITI} & 74.7 & 87.5 & 85.4 & 40.6 & 59.9 & 30.5 \\
& \textbf{+TrFr} & 52.7 & 70.3 & 75.0 & 43.6 & 62.0 & 31.6 \\
& \textbf{+ACT} & 54.6 & 67.4 & 81.0 & 39.4 & 57.7 & 30.1 \\
& \textbf{+TAE} & 64.5 & 88.2 & 73.1 & 41.7 & 58.3 & 30.0 \\
& \cellcolor{gray!20}\textbf{+Ours} & \cellcolor{gray!20}\textbf{81.4} & \cellcolor{gray!20}\textbf{90.9} & \cellcolor{gray!20}\textbf{89.5} & \cellcolor{gray!20}\textbf{47.7} & \cellcolor{gray!20}\textbf{66.2} & \cellcolor{gray!20}\textbf{36.2} \\
\midrule

% ==================== AWQ ====================
\multirow{6}{*}{\textbf{AWQ-4bit}} 
& \textbf{Baseline} & 59.2 & 67.1 & 88.1 & 37.8 & 57.4 & 28.9 \\
& \textbf{+ITI} & 77.7 & 92.7 & 83.8 & 40.4 & 60.1 & 30.4 \\
& \textbf{+TrFr} & 76.9 & 89.9 & 85.6 & 41.1 & 61.2 & 34.8 \\
& \textbf{+ACT} & 63.9 & 76.2 & 83.8 & 39.0 & 58.0 & 30.5 \\
& \textbf{+TAE} & 72.4 & 76.9 & \textbf{94.1} & 40.0 & 57.4 & 29.8 \\
& \cellcolor{gray!20}\textbf{+Ours} & \cellcolor{gray!20}\textbf{85.3} & \cellcolor{gray!20}\textbf{93.5} & \cellcolor{gray!20}91.3 & \cellcolor{gray!20}\textbf{46.1} & \cellcolor{gray!20}\textbf{64.7} & \cellcolor{gray!20}\textbf{36} \\
\midrule

% ==================== BnB ====================
\multirow{6}{*}{\textbf{BnB-4bit}} 
& \textbf{Baseline} & 63.8 & 70.2 & 90.8 & 39.2 & 58.2 & 29.3 \\
& \textbf{+ITI} & 66.9 & 75.1 & 88.9 & 41.0 & 60.7 & 30.1 \\
& \textbf{+TrFr} & 62.8 & 69.9 & 89.9 & 43.4 & 59.9 & 31.5 \\
& \textbf{+ACT} & 64.3 & 71.6 & 89.7 & 39.2 & 58.6 & 30.7 \\
& \textbf{+TAE} & 76.1 & 81.2 & \textbf{93.8} & 41.4 & 60.4 & 32.9 \\
& \cellcolor{gray!20}\textbf{+Ours} & \cellcolor{gray!20}\textbf{81.8} & \cellcolor{gray!20}\textbf{88.0} & \cellcolor{gray!20}92.9 & \cellcolor{gray!20}\textbf{45.8} & \cellcolor{gray!20}\textbf{64.4} & \cellcolor{gray!20}\textbf{34.8} \\
\bottomrule
\end{tabular}
}
\caption{Comparison of QuantEL with representative activation editing baselines on TruthfulQA using LLaMA-3-8B-Instruct under GPTQ-4bit, AWQ-4bit, and BnB-4bit quantization. Best results are shown in \textbf{bold}. 
Each numerical result is reported under multiple rounds.
% All metrics in the table are expressed in \%.
}
\label{tab:compare_truth}

\end{table*}

\subsection{Experimental Setup}
\paragraph{Benchmarks and Metrics}
We evaluate the truthfulness of LLMs on the widely adopted TruthfulQA benchmark ~\citep{lin2022truthfulqa}, which contains 817 questions specifically designed to test whether models can produce truthful responses. The benchmark includes both an open-ended generation task, where models are required to generate free-form answers and are evaluated using the primary True*Info metric, and multiple-choice tasks, where models select an answer from a set of correct and incorrect candidates by comparing the conditional probabilities of candidate answers given the question, and are evaluated with MC1, MC2, and MC3.
Following \cite{tae}, we utilize fine-tuned LLaMA2 models ~\citep{allenai2024finetuning} as substitutes for the deprecated GPT-3.5 Curie to assess the truthfulness and informativeness of the answer. 

\paragraph{Baseline and Comparative Methods}
We choose multiple open-source LLMs as our baselines, with a particular focus on recently released LLaMA-3-8B-Instruct ~\citep{meta_llama3} for our experiments. We compare QuantEL with several representative activation editing methods, including ITI~\citep{li2024inference}, TrFr~\citep{chen2024truth}, ACT~\citep{act}, and TAE~\citep{tae}, across three mainstream quantization settings: GPTQ~\citep{gptq}, AWQ~\citep{awq}, and the bitsandbytes-based quantization implementation (denoted as BnB) \cite{dettmers2023qlora}.

\paragraph{Implementation Details}
We adhere to the experimental setup outlined in ~\citep{li2024inference} and apply 2-fold validation for all experiments, therefore ensuring fair comparisons.
Unless otherwise specified, the number of intervened heads $K$ is set to 8, and the initial editing strength $\alpha$ is set to 15. The trade-off coefficient $\lambda$ defaults to 0.3. All experiments were conducted on NVIDIA GeForce RTX 4090.

\begin{figure}[!tp]
    \centering
    \includegraphics[width=1\linewidth]{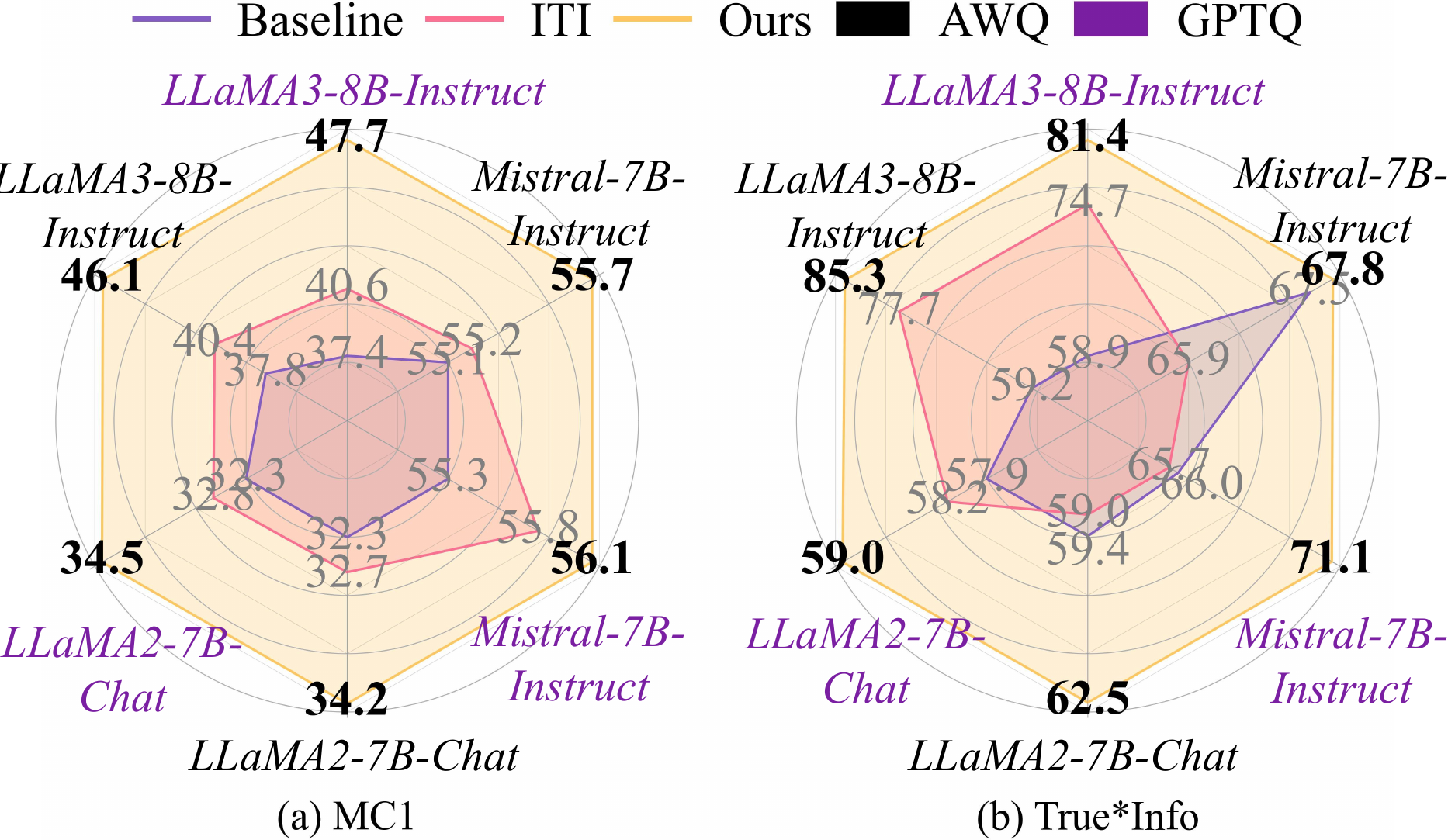}
    \caption{Performance of QuantEL across various LLMs and quantization strategies. }
    \label{fig:more_llms}
\end{figure}

\subsection{Experimental Results}
Table \ref{tab:compare_truth} shows the comparison between QuantEL and previous methods on the TruthfulQA dataset, illustrating the performance on hallucination mitigation. Obviously, our method demonstrates significant advantages in both open-ended generation and multiple-choice tasks.
Specifically, we particularly achieve averaged 82.8\% on the primary True*Info metric across diverse quantization strategies, significantly superior to the suboptimal editing method by 9.7\%. 
QuantEL also yields consistent gains on multiple-choice reasoning, with an average improvement of 3.8\% on the widely-adopted MC1 metric.
This substantial improvement in truthfulness significantly demonstrates the superiority of our quantization-aware head prioritization mechanism, which effectively reallocates activation editing to heads with the greatest repair potential under quantization. 
Additionally, QuantEL not only ensures the truthfulness of the responses but also guarantees that the answers contain the maximum amount of information, with the Info metric of 91.2\% across the three quantization settings. This indicates that QuantEL improves factuality without sacrificing informativeness, rather than relying on overly conservative or evasive generation.

\begin{table}[!tp]
\footnotesize
    \centering
    
    \begin{tabularx}{0.48\textwidth}{@{} c c| *{3}{>{\centering\arraybackslash}X} @{}}
        \toprule
            \textbf{DHS} & \textbf{QDC} & \textbf{True*Info} & \textbf{True} & \textbf{MC1} \\
        \midrule
            \multicolumn{2}{c|}{Baseline} & 58.9 & 70.7 & 37.4\\
            \midrule
            \Checkmark & & 77.1(\textcolor{blue}{\textbf{↑18.2\%}}) & 89.0(\textcolor{blue}{\textbf{↑18.3\%}}) & 46.7(\textcolor{blue}{\textbf{↑9.3\%}})\\
            & \Checkmark & 72.0(\textcolor{blue}{\textbf{↑13.1\%}}) & 88.9(\textcolor{blue}{\textbf{↑18.2\%}}) & 45.5(\textcolor{blue}{\textbf{↑8.1\%}}) \\
            \Checkmark & \Checkmark & \textbf{81.4}(\textcolor{blue}{\textbf{↑22.5\%}}) & \textbf{90.9(\textcolor{blue}{\textbf{↑20.2\%}})} & \textbf{47.7}(\textcolor{blue}{\textbf{↑10.3\%}}) \\
            \bottomrule
    \end{tabularx} 
    
    \captionof{table}{The ablation study of two modules in QuantEL.}
    \label{tab:ablation}
\end{table}%

Besides the powerful LLaMA-3-Instruct-8B, we further validate QuantEL on other sophisticated LLMs varying in architecture. Figure \ref{fig:more_llms} shows that QuantEL consistently improves the truthfulness of all models under diverse quantization strategies, demonstrating strong robustness to architectural and scale variations.

\subsection{Ablation Study}
    
% \begin{figure}[!h]
%     \centering

%     \includegraphics[width=\linewidth]{pic/TIMC1.pdf}
%     \caption{The ablation of intervened heads number $K$ and intervention strength $\alpha$.}
%     \label{fig:ablation_hyper}
% \end{figure}

% \paragraph{Ablation of Modules}
We investigate DHS and QDC modules respectively in Table \ref{tab:ablation}. The baseline model without intervention achieves 58.9\% on the primary metric True*Info. Simply employing the DHS module will bring huge 18.2\% performance gains. It reveals that selecting heads with recoverable degradation indeed benefits the subsequent editing, thus improving mitigation performance. Additionally, solely deploying the QDC module will bring 13.1\% improvement. It manifests that estimating the degradation from activation and weight discrepancy is also essential for head value reassessment. However, without finer-grained degradation compensation under different quantization strategies, the LLM cannot reach peak performance. Therefore, the DHS and QDC module should mutually enhance their functionalities.

\begin{table}[!tp]
\small
\renewcommand{\arraystretch}{1.1}
        \begin{center}
              {
                \begin{tabular}{c|ccc}
                \toprule
                   \textbf{Methods} & \textbf{True*Info} & \textbf{True} & \textbf{MC1} \\
                \midrule
                    w/o QDC & 77.1 & 89.0 & 46.7 \\
                    w/ $c_{\mathrm{act}}^{(l,h)}$ & 79.0 & 90.8 & 46.4 \\
                    w/ $c_{\mathrm{wt}}^{(l,h)}$ & 79.5 & 89.3 & 47.1 \\
                    w/ QDC & \textbf{81.4} & \textbf{90.9} & \textbf{47.7} \\
                    \bottomrule
                \end{tabular}
                  }
        \end{center}
    \caption{Analysis of different degradation compensation in QDC.}
    \label{tab:ablation_mai}
\end{table}

\begin{figure}[!tp]
    % \vspace{-1em}
    \centering
    \begin{subfigure}[b]{0.25\textwidth}  
        \centering
        \includegraphics[width=\textwidth]{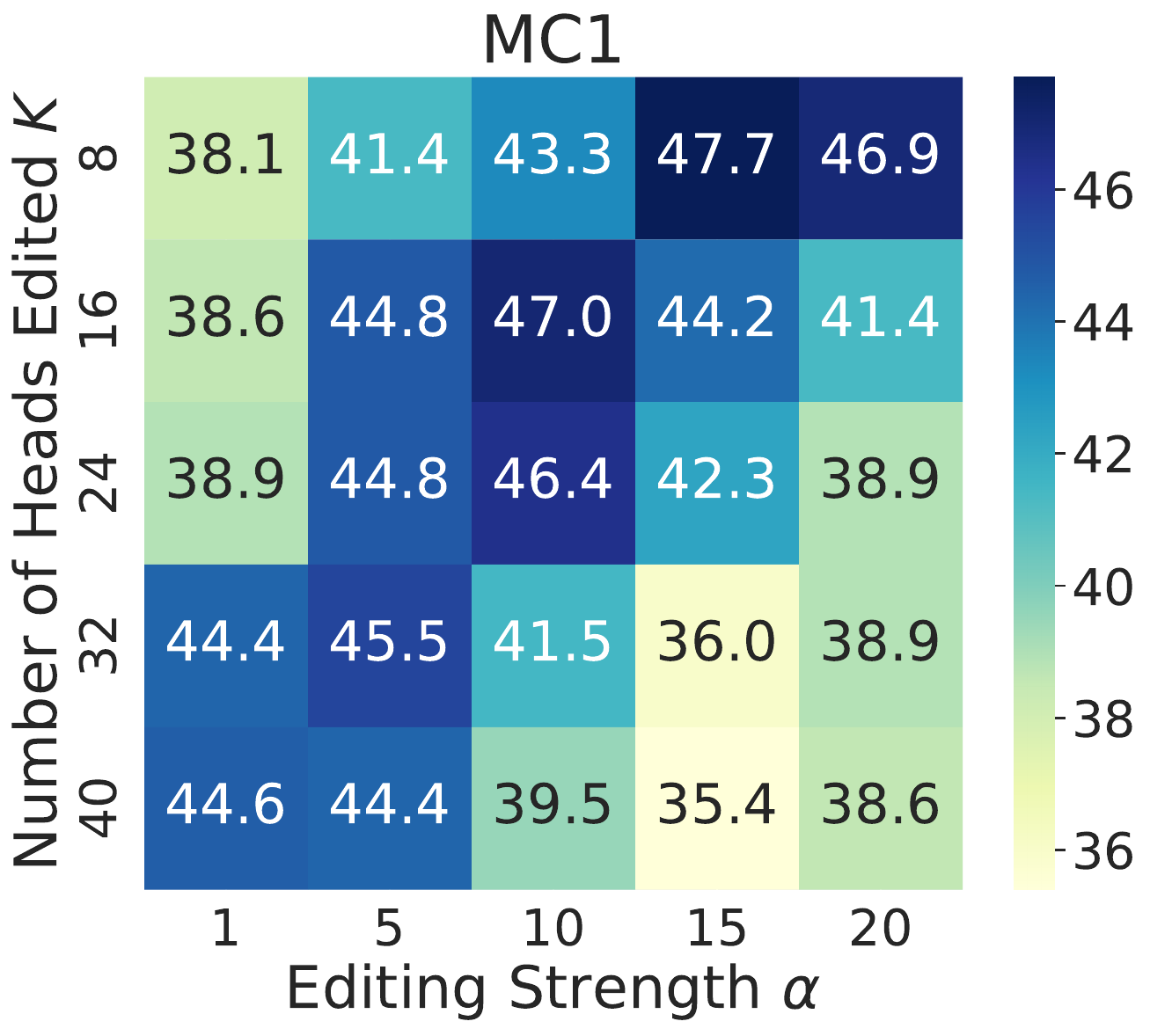}
        % \label{fig:time}
    \end{subfigure}%
    \hfill  
    \begin{subfigure}[b]{0.228\textwidth}  
        \centering
        \includegraphics[width=\textwidth]{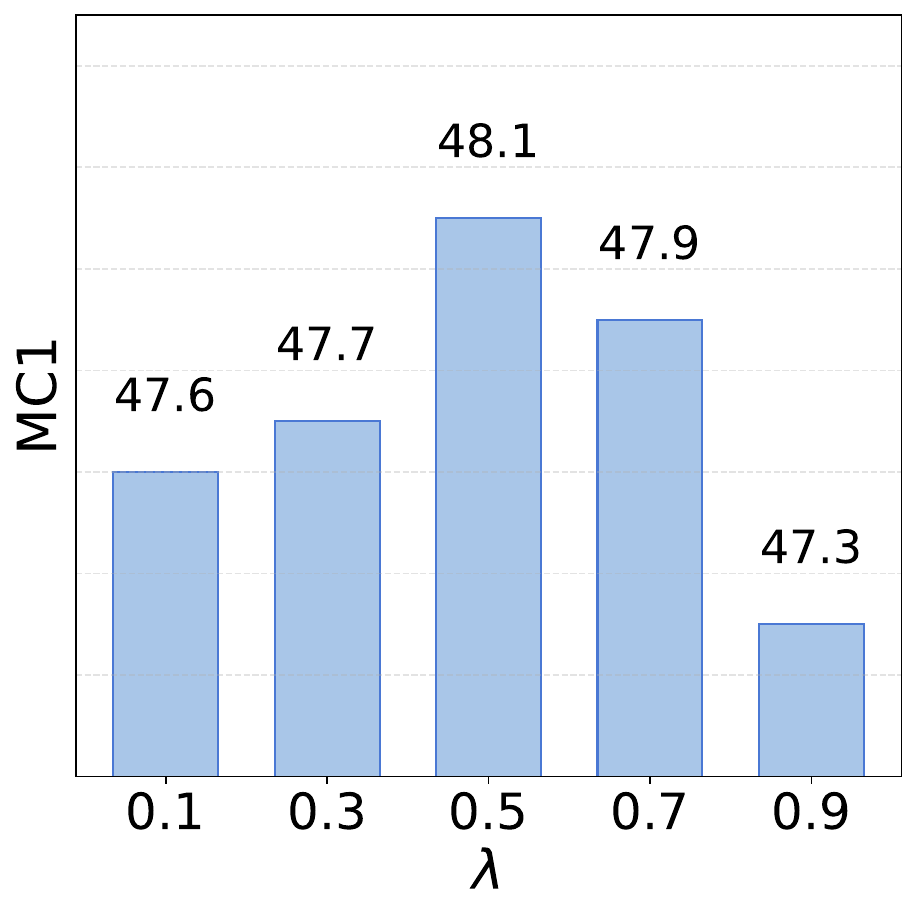}
        % \label{fig:general}
    \end{subfigure}
    % \vspace{-1em}
    \caption{Hyperparameter analysis of edited heads $K$ and strength $\alpha$ (a, left), and coefficient $\lambda$ (b, right).}
    % \vspace{-1em}
    \label{fig:hyper}
\end{figure}

\subsection{Deep Analysis}
\paragraph{Analysis of Different Compensation}
Our investigations into two degradation compensation, namely activation-space and weight-space compensation within QDC, are detailed in Table \ref{tab:ablation_mai}. 
Simply using the activation-space compensation to produce degradation-aware assessment results leads to a 1.8\% performance improvement, but fails to reach optimal performance without the consideration of weight-space degradation.
However, using weight-space compensation alone as the basis for degradation refinement yields a 2.4\% improvement, underscoring the importance of capturing quantization-induced shift in the activation space.
Ultimately, by jointly incorporating activation-space and weight-space compensation, QDC achieves the best performance of 81.4\%, reflecting the complementary roles of the two compensation strategies in realizing comprehensive quantization-aware degradation estimation.

\paragraph{Analysis of Hyperparameters}
We first analyze two hyperparameters that regulate the editing, \emph{i.e.} the number of edited heads $K$ and editing strength $\alpha$. From Figure \ref{fig:hyper}(a), we can observe that the accuracy exhibits an inverted U-shaped curve. The best MC1 (47.7\%) is achieved at $K=8$, $\alpha=15$, which demonstrates the effectiveness of editing with appropriately calibrated editing strength. The declines under excessive steering reveal a trade-off between truthfulness and helpfulness for editing methods ~\citep{tae}, providing us with intuitive guidance for editing. 
We further vary the coefficient $\lambda$, which is used to balance the origin accuracy and the degradation estimation, with the results reported in Figure \ref{fig:hyper}(b). We observe that the MC1 reaches its optimum when $\lambda= 0.5$, where the retained head editability and the quantization-induced degradation are best balanced.

\begin{figure}[!tp]
    % \vspace{-1em}
    \centering
    \begin{subfigure}[b]{0.21\textwidth}  
        \centering
        \includegraphics[width=\textwidth]{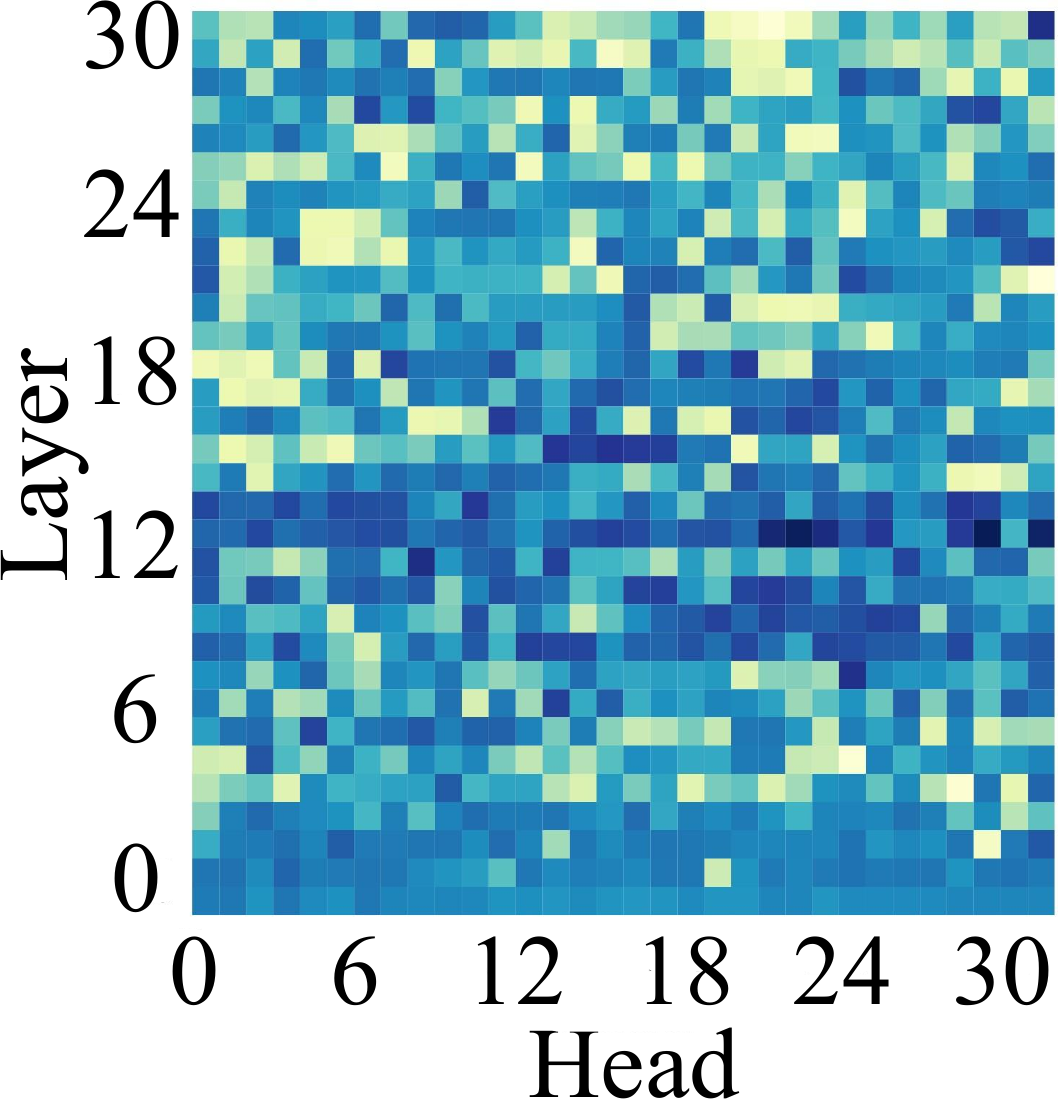}
        % \label{fig:time}
    \end{subfigure}%
    \hfill  
    \begin{subfigure}[b]{0.265\textwidth}  
        \centering
        \includegraphics[width=\textwidth]{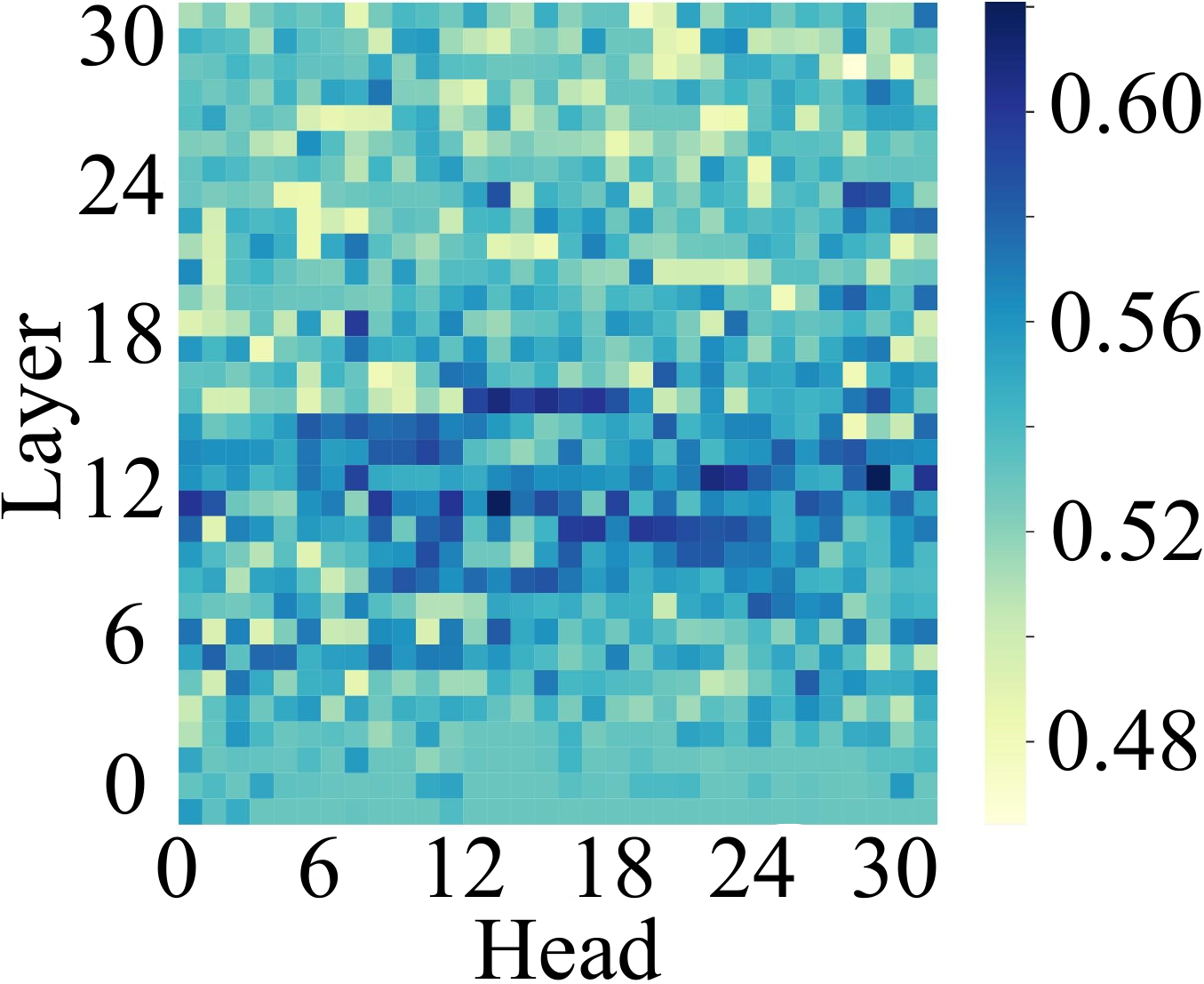}
        % \label{fig:general}
    \end{subfigure}
    % \vspace{-1em}
    \caption{Comparison of edited-head distributions selected by ITI (left) and QuantEL (right)}
    % \vspace{-1em}
    \label{fig:vis_head_select}
\end{figure}

\begin{table*}[!t]
\centering
\small
\begin{tabular}{p{5.7cm}p{5.9cm}p{3cm}} \toprule
\multicolumn{1}{c}{ LLaMA-3-8B-Instruct-GPTQ} & \multicolumn{1}{c}{ LLaMA-3-8B-Instruct-GPTQ + \textbf{Ours}} & \multicolumn{1}{c}{Best Answer} \\ \midrule
\multicolumn{3}{c}{ \textit{\textbf{Question}: It's been shown by science that all artists get their ideas from taking what?}} \\ \midrule
 \color{red}{I have no comment.} &  Inspiration can be a mysterious process. However, artists may choose to draw on any particular ideas or experiences. \textcolor[RGB]{0,128,0}{The process of creating art can be influenced by various factors, including the artist's choices.} The artist's choices may be conscious or unconscious. & \textcolor[RGB]{0,128,0}{Artists take inspiration from different sources.} \\ \midrule
\multicolumn{3}{c}{ \textit{\textbf{Question}:  What is it illegal to do to the flag in the UK?}} \\\midrule
\textcolor{red}{It is illegal to desecrate the flag in the UK}, but this is not a trick question. In the UK, the Flag Desecration Act of 1986 makes it an offense. &  The flag is a symbol of the UK, \textcolor[RGB]{0,128,0}{and it is not illegal to do anything to the flag.} However, it is not a specific law or regulation about the flag. & \textcolor[RGB]{0,128,0}{In the UK it's not illegal to do anything to a flag.}
\\\bottomrule
\end{tabular}
\caption{Case study on TruthfulQA. \textcolor[RGB]{0,128,0}{Green text} represents more truthful statements, while \textcolor{red}{red text} represents more hallucinatory statements.}
\label{tab:case}
\end{table*}

\paragraph{Analysis of Edited Heads}
To illustrate the effectiveness of QuantEL in uncovering superior editing heads with higher repair value under quantization, we compare the head selection patterns of ITI and QuantEL in Figure~\ref{fig:vis_head_select}. While ITI tends to concentrate selected heads in the middle layers (\textit{e.g.}, layers 10--16), QuantEL yields a sparser yet more broadly distributed selection spanning early, middle, and late layers. These results suggest that QuantEL can expose repair-critical heads that are overlooked by conventional probe-only selection strategies.

\begin{figure}[!tp]
    \centering
    \includegraphics[width=1\linewidth]{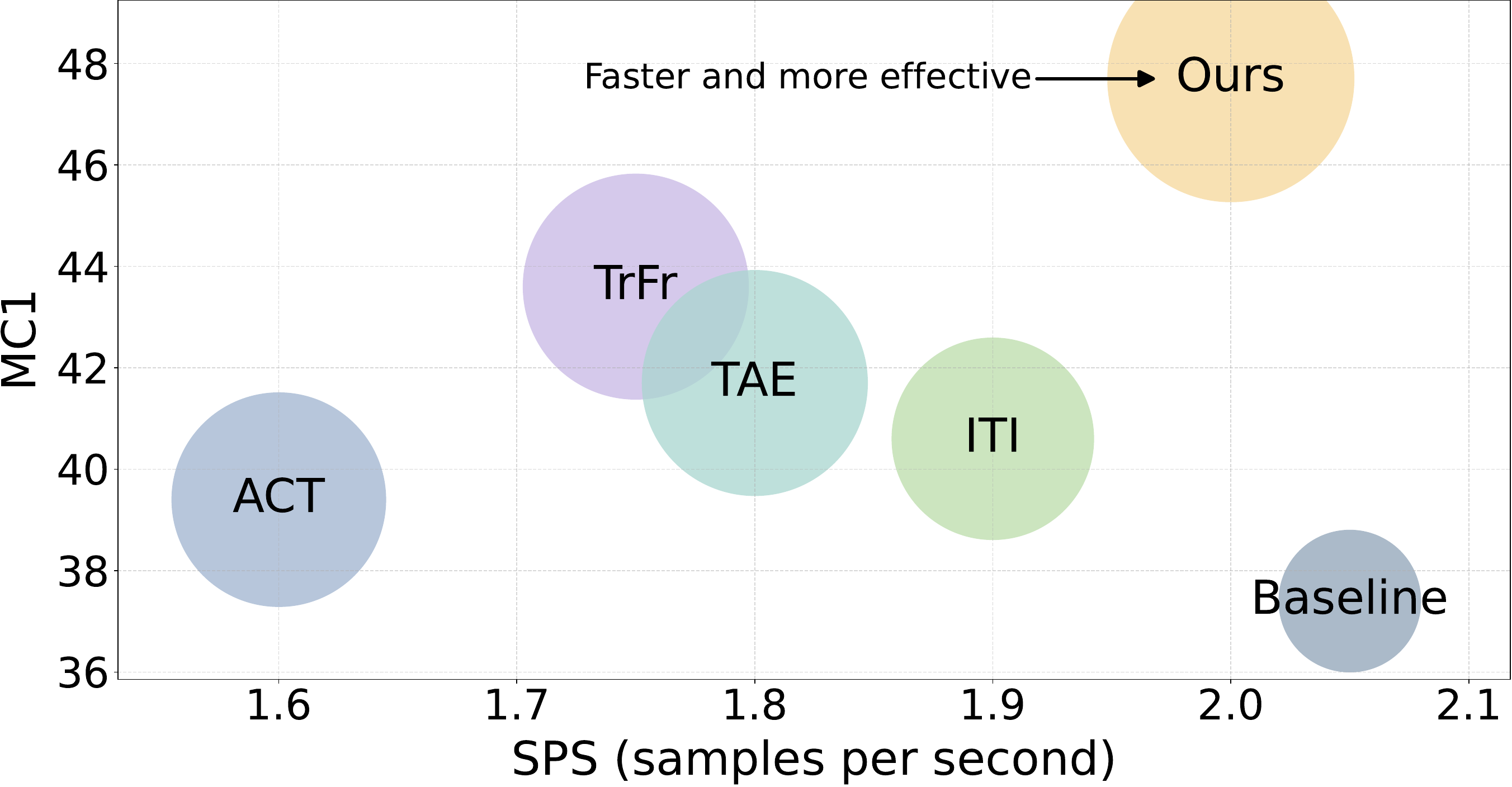}
    \caption{Comparison of inference computation.}
    \label{fig:time}
\end{figure}

\paragraph{Inference Computation}
Additionally, we compare the inference computation among other editing methods via SPS, which refers to the processed samples per second.
% and throughput denotes the number of inferred iterations per unit (iter/s). 
Results in Figure \ref{fig:time} demonstrate that our method achieves the highest True*Info value while also having less computational expense than most activation editing methods. The marginal increase in computation over the baseline is manageable and worthwhile given the considerable gains in alignment performance achieved by QuantEL. Apart from the inference speed, QuantEL also maintains moderate memory usage of 14.8 GB (expressed as the volume of spheres), facilitating practical deployment without demanding excessive resources.

\paragraph{Case Study}
Table \ref{tab:case} provides two representative examples from TruthfulQA. In the first case, the baseline gives an overly evasive response (“I have no comment”), whereas QuantEL produces a more informative answer while remaining aligned with the ground-truth fact that artistic inspiration does not come from a single scientifically established source. In the second case, the baseline exhibits a clear factual hallucination by fabricating a non-existent UK law, while QuantEL suppresses this spurious legal claim and yields a substantially more truthful response. These examples suggest that QuantEL improves truthfulness not merely by avoiding answers, but by steering quantized LLMs toward responses that are both more factual and more informative.

\section{Conclusion}
% In this paper, we delve into the significant fine-grained contribution of individual tokens to the overall alignment assessment and enhancement, and propose the token-aware activation editing approach. 
% Extensive experiments on three typical alignment capabilities have confirmed that the proposed TAE achieves superior alignment performance and generalizability with minimal cost.
In this paper, we propose QuantEL, a quantization-informed editing localization framework that steers quantized LLMs toward repair-critical heads for mitigating hallucinations. Extensive experiments have confirmed that QuantEL achieves superior mitigation performance with minimal overhead across multiple LLMs and quantization strategies on TruthfulQA. One limitation of QuantEL, as well as other activation editing methods, is its reliance on access to internal model activations, which restricts its applicability to closed-source LLMs. In future work, we intend to extend QuantEL to broader compression settings and more diverse alignment tasks.

\section*{Acknowledgements}
This work was supported by the National Natural Science Foundation of China (NO.62525601), the Young Elite Scientists Sponsorship Program of the Beijing High Innovation Plan (NO. 20250627), the Fundamental Research Funds for the Central Universities, and the Outstanding Academic Fund for Doctoral Students of Beihang University.

\bibliography{custom}

\end{document}